\pdfoutput=1
\documentclass[letterpaper,10pt,conference]{ieeeconf}
\IEEEoverridecommandlockouts
\usepackage{amsmath,amssymb}
\usepackage{graphicx}
\usepackage{booktabs}
\usepackage{multirow}
\usepackage{tabularx}
\usepackage[table]{xcolor}
\usepackage{url}
\usepackage{placeins}
\usepackage{afterpage}
\usepackage{stfloats}
\makeatletter
\let\NAT@parse\undefined
\makeatother
\usepackage[hidelinks]{hyperref}
\definecolor{tablerow}{HTML}{F5F3F1}
\newcommand{\method}{S\textsuperscript{2}VPR}
\newcommand{\Rone}{R@1}

\newcommand{\resultpair}[3]{\shortstack{#1\\[-0.8pt]{\bfseries #2}}}
\newcommand{\gridresult}[4]{\shortstack{#1\,{\color{gray}(#2)}\\#3\,{\color{gray}(#4)}}}
\newcommand{\gridbest}[4]{\cellcolor{tablerow}\shortstack{\textbf{#1}\,{\color{gray}(#2)}\\\textbf{#3}\,{\color{gray}(#4)}}}

\title{\LARGE \bf \method: A Universal Framework for UAV Visual Place Recognition through Single to Sequence Inference}
\author{Yongzhao Sun$^{1*}$, Mengfan He$^{1*}$, Xingyu Shao$^{1}$, Minglei Li$^{1}$,\\
Chunyu Li$^{2\dagger}$, Ziyang Meng$^{1}$, and Kejun Shang$^{3}$%
\thanks{$^{1}$Tsinghua University, Beijing, China. $^{2}$Beijing Institute of Technology, Beijing, China. $^{3}$Beijing Institute of Automatic Control Equipment, Beijing, China. $^{*}$Equal contribution. $^{\dagger}$Corresponding author: {\tt\small lcyfly1@163.com}.}%
}

\begin{document}
\maketitle
\thispagestyle{empty}
\pagestyle{empty}

\begin{abstract}
\linespread{0.95}\selectfont%
UAV visual place recognition (VPR) supports GNSS denied navigation by matching an aerial query image to a georeferenced map, but changes in viewpoint, appearance, and especially scale often make a single full-image match ambiguous. We address these limitations with \method, a backbone-agnostic inference framework for UAV VPR that requires no additional training. Instead of representing the full query with a single descriptor, \method{} converts it into a pseudo sequence of overlapping crops and uses a frozen VPR backbone to extract a descriptor from each crop and map image. Similarities between crop and map descriptors provide measurement likelihoods, while the known displacements between crop centers define deterministic ground plane motion for Monte Carlo localization over the full map. Across eleven general VPR backbones, \method{} improves mean \Rone{} by 20.58 and 10.41 percentage points on MHFlight and AnyVisLoc, respectively. With only one map scale per dataset, it exceeds multiscale map single image retrieval by 11.37 and 6.26 points while reducing the respective map stores by 92.86\% and 70.65\%. These results establish \method{} as a general framework for aerial VPR across diverse backbones and map configurations. Code: {\urlstyle{same}\url{https://github.com/xiaoxiaoxiaofeifeifei/s2vpr}}
\end{abstract}

\section{Introduction}
\label{sec:intro}
Unmanned aerial vehicle (UAV) visual place recognition (VPR) supports map-based localization when the global navigation satellite system (GNSS) is unavailable by retrieving georeferenced images with overlapping content~\cite{lowry2016survey,garg2021where,zhang2021survey}. Aerial imagery introduces distinct challenges: changes in flight altitude and viewpoint alter ground coverage, apparent scale, and visible scene layout, while fields, roads, and rooftops form repetitive patterns over large areas. The same location can therefore appear substantially different, whereas distant locations may look similar. Modern global descriptors make retrieval scalable and increasingly robust~\cite{arandjelovic2016netvlad,berton2022cosplace,izquierdo2024salad,keetha2023anyloc}, yet a single descriptor collapses all spatial evidence in the query into one vector. This representation is especially vulnerable to aerial scale variation and perceptual ambiguity because it cannot enforce agreement among ordered query regions.

Existing methods improve aerial retrieval through specialized representations, query transformations, or multiscale map databases. Height specific partitions and multiple map zoom levels increase scale coverage~\cite{he2026hevpr,heo2026tileloc}, while local descriptor architectures aggregate evidence across query regions~\cite{hausler2021patchnetvlad}. These strategies redesign the representation, query processing, or map organization, yet do not enforce spatial order to reject isolated matches in repetitive scenes. Descriptor specific solutions also require redesign or retraining when the backbone changes.

Spatial consistency provides another way to reject ambiguous matches. Sequence based localization exploits this principle across consecutive frames: SeqSLAM~\cite{milford2012seqslam}, hidden Markov model (HMM) sequence matching~\cite{hansen2014hmm}, and learned sequential descriptors~\cite{mereu2022seqvlad} enforce consistency across successive observations. Particle filter-based UAV localization methods similarly propagate pose hypotheses using odometry and compare camera images with an orthophoto~\cite{jurevicius2019pf,kinnari2021geoloc,kinnari2022season}. In these methods, continuity comes from multiple frames captured as the platform moves. This motivates deriving ordered constraints for map alignment from a single UAV image without temporal input or retraining.

Our key observation is that dense overlapping crops have known centers and order. Their relative offsets provide pseudo motion. We define crop-to-map similarities as the cosine similarity scores between each crop descriptor and all map descriptors; these scores provide repeated observations for particle filtering. Although the global map location and orientation remain unknown, a particle filter can maintain competing alignments and favor hypotheses that explain the ordered crops, suppressing isolated similarities inconsistent with the pseudo motion.

\begin{figure*}[t]
\centering
\includegraphics[width=0.95\textwidth,trim=2bp 7bp 8bp 10bp,clip]{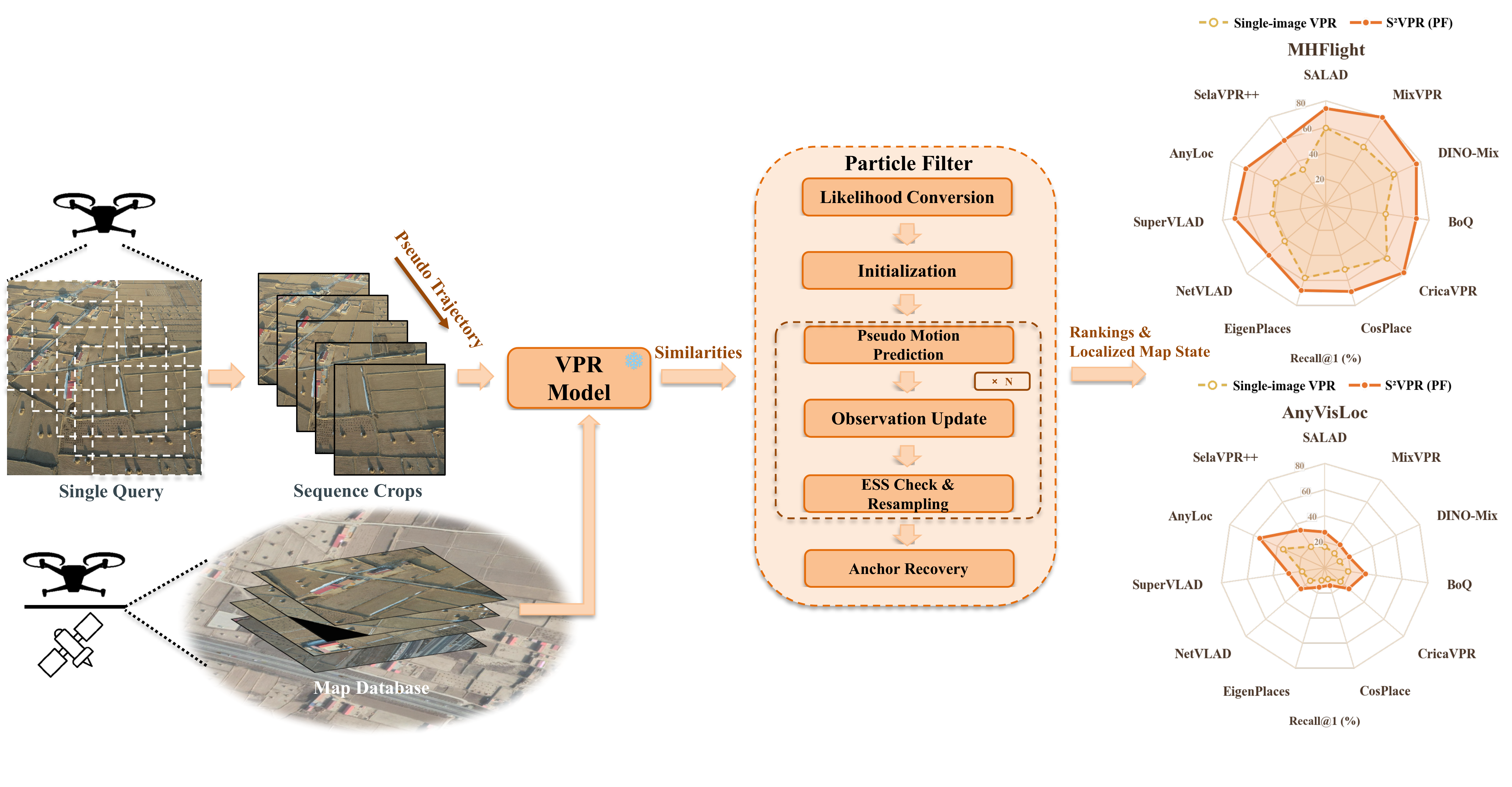}
\caption{Overview of \method{}. A single query is converted into ordered crops, encoded by a replaceable frozen VPR backbone, and localized by full map particle filtering. The radar plots summarize cross backbone R@1 on MHFlight and AnyVisLoc.}
\label{fig:overview}
\end{figure*}

This reasoning leads to \method, illustrated in Fig.~\ref{fig:overview}. Rather than designing another specialized aerial descriptor, the framework treats an existing frozen VPR model as a replaceable measurement function. It converts one query into an ordered crop sequence, performs particle filtering over the full map, and ranks the recovered query centers. The method takes crop-to-map similarities, crop centers, map coordinates, and available camera geometry as inputs. The same inference procedure can therefore be used with different descriptor architectures without retraining the inference module. Our contributions are:
\begin{itemize}
\hyphenpenalty=10000
\exhyphenpenalty=10000
\item We formulate single image aerial VPR as ordered regional inference, converting overlapping crops with known relative positions into spatially structured observations.
\item We develop a training free, backbone agnostic geometry layer that couples crop-to-map similarities with deterministic crop displacement through full map particle filtering.
\item Across eleven frozen backbones on MHFlight and AnyVisLoc, \method{} improves localization in farmland and urban environments. Using a single map scale, it surpasses multiscale single image retrieval with 70.65--92.86\% fewer map states.
\end{itemize}

\section{Related Work}
\label{sec:related}
\subsection{Aerial Visual Place Recognition}
Aerial VPR must bridge changes in viewpoint, ground coverage, and appearance between UAV queries and map images. Even after both images are resized to the same network input, they may depict different physical extents, while repetitive roads, fields, and rooftops introduce visually similar distractors. Prior evaluations show that map zoom and tile overlap strongly affect aerial retrieval~\cite{moskalenko2025aerial}. Recent benchmarks further expose substantial variation in altitude, viewpoint, and map coverage across urban and rural environments~\cite{dai2024denseuav,ye2026anyvisloc}.

Existing approaches use specialized representations, query normalization, or multiscale databases. MultiRes NetVLAD aggregates an image pyramid into one global descriptor~\cite{khaliq2022multires}, Patch NetVLAD compares local evidence at multiple scales~\cite{hausler2021patchnetvlad}, and GeoCluster aggregates spatial regions for aerial place recognition~\cite{chen2024geocluster}. HE VPR estimates height and selects a corresponding database partition, introducing MHFlight as a variable altitude benchmark~\cite{he2026hevpr}. Other protocols construct map tiles at several zoom levels or adapt query coverage using camera geometry~\cite{moskalenko2025aerial,ye2026anyvisloc}. Although effective, these solutions tie inference to a particular representation, query transformation, or database design. More importantly, they do not explicitly use the relative spatial arrangement among regions within a single query to constrain map alignment. \method{} instead provides a shared framework that keeps the VPR encoder frozen, retains one map scale, and uses ordered crop evidence to constrain localization.

\subsection{Continuous Localization from Sequential Evidence}
\begingroup
\setlength{\parskip}{0pt}
Continuous localization reduces perceptual aliasing by requiring successive observations to agree with a plausible path. SeqSLAM searches for consistent paths through an image difference matrix~\cite{milford2012seqslam}, and HMM matching uses Viterbi decoding to recover the most likely route~\cite{hansen2014hmm}. Learned methods encode temporal context in sequence descriptors or sequence matching objectives~\cite{garg2021seqnet,garg2022seqmatchnet,mereu2022seqvlad}. Cross view sequence localization similarly aggregates consecutive camera frames before matching them with aerial imagery~\cite{zhang2023crossviewsequence}. In every case, continuity is supplied by multiple frames captured as the platform moves.

Probabilistic localization represents this continuity as a belief over pose. Monte Carlo localization alternates motion prediction, observation update, and resampling~\cite{dellaert1999mcl,thrun2000mixture}. UAV localization methods use particle filtering with visual odometry, inertial motion, and orthophoto similarity~\cite{jurevicius2019pf,kinnari2021geoloc}; later work improves seasonal robustness and global recovery over large maps~\cite{kinnari2022season,kinnari2023lsvl}. TileLoc couples sequential VPR with public tile maps~\cite{heo2026tileloc}, while uncertainty aware cross view localization integrates pose distributions over time~\cite{fervers2023uncertainty}. These methods demonstrate the value of relative spatial consistency for disambiguating individual visual matches. In aerial VPR, however, this constraint is usually supplied by motion across multiple frames, while the known arrangement of regions within a single image remains underused. Our formulation draws an analogy to visual scanning: localization is refined by examining nearby details in a known order instead of judging the entire view at once. \method{} realizes this principle by treating ordered crops as repeated observations and their center displacements as pseudo motion, allowing each query to be localized independently with a frozen VPR backbone.
\par
\endgroup

\section{Method}
\label{sec:method}
Let \(I\) be a single UAV query and \(D_1,\ldots,D_M\) the georeferenced
map images, where \(m_j\in\mathbb R^2\) is the metric center of \(D_j\).
The objective is to rank all \(M\) map states by their correspondence to the
location of \(I\). To solve this task, \method{} comprises a map database, an ordered crop generator, a pseudo
trajectory generator, a frozen VPR encoder, and a full map particle filter.
Offline, the map images and metric centers are prepared, and their descriptors
are cached once per backbone. Online, ordered crops and the available geometry
define a pseudo trajectory, while the same backbone computes crop-to-map
similarities. The particle filter integrates these similarities along the
pseudo trajectory to rank the map states. Only descriptor extraction depends
on the backbone.

\begin{figure*}[!t]
\centering
\makebox[\textwidth][c]{\includegraphics[width=1.02\textwidth]{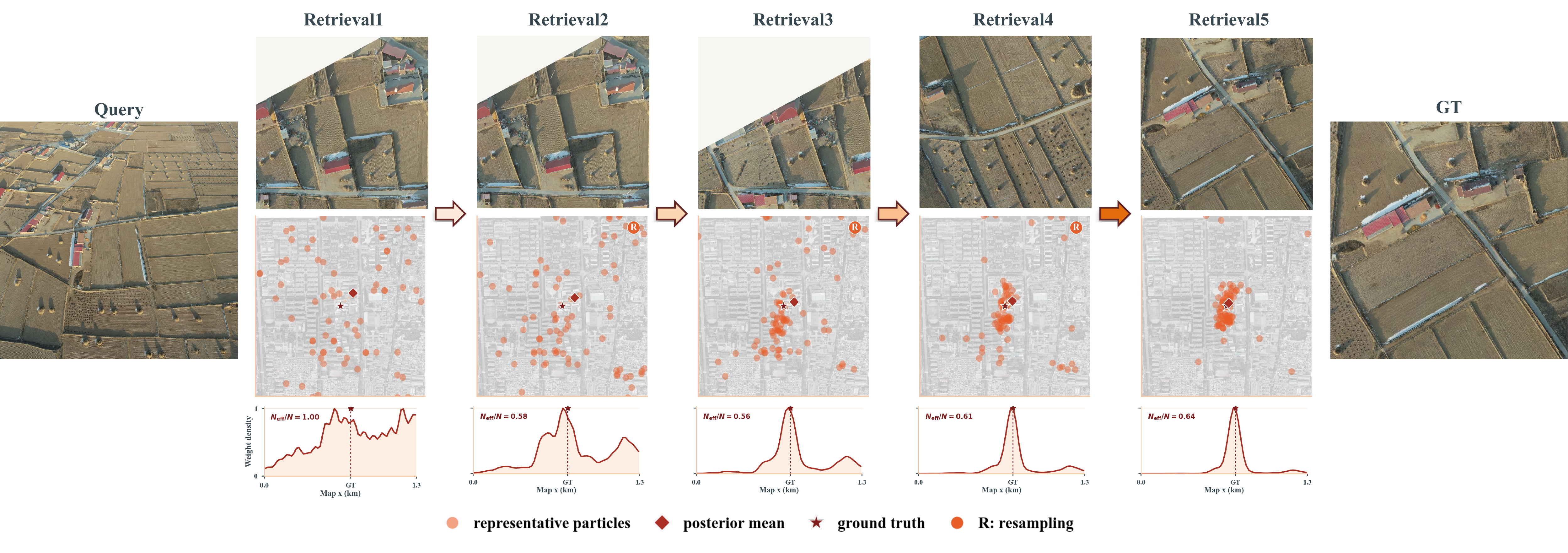}}
\caption{Five-step \method{} localization for a single query. Each crop
observation updates the particle posterior and yields a new maximum-posterior
database state. Representative particles (orange) progressively concentrate
near the ground-truth location (star), while the posterior mean (red diamond)
converges accordingly; R denotes resampling. The horizontal weight-density
profiles sharpen around the ground-truth coordinate, and
\(N_{\mathrm{eff}}/N_p\) reports the effective particle fraction.}
\label{fig:pf-dynamics}
\end{figure*}

\subsection{Crop Geometry and Pseudo Trajectory}
The online crop generator extracts \(N\) overlapping crops
\(\{I_t\}_{t=0}^{N-1}\) from \(I\).
Let \(c_t=(u_t,v_t)\) denote the center of crop \(I_t\) relative to the query
center. Its horizontal and vertical displacements are normalized by the query
width and height, respectively. Let \(\rho_x\) and \(\rho_y\)
denote the crop width and height fractions. The diagonal sequence follows
\begin{equation}
c_t=\left(\frac{t}{N-1}-\frac{1}{2}\right)
\begin{bmatrix}1-\rho_x\\1-\rho_y\end{bmatrix}.
\label{eq:crop-centers}
\end{equation}
The crops traverse the feasible center region from upper left to lower right. We
use \(N=5\) in all main experiments.

The crop fractions and metric motion depend on the ground coverage of the
query. Let \(G_x\) and \(G_y\) be the ground width and height covered by the
full image. MHFlight provides height \(h\) but no calibrated camera geometry,
so we use
\begin{equation}
G_x=G_y=\kappa h,\qquad \rho_x=\rho_y=\frac{2}{3},
\label{eq:jimo-geometry}
\end{equation}
where \(\kappa=1.75\) is selected by the cross-trajectory calibration
described in Sec.~\ref{sec:protocols}.
AnyVisLoc provides camera intrinsics, relative altitude, pitch, and map
resolution. For a center square with side length \(s=\min(H,W)\), altitude \(z\), focal
lengths \((f_x,f_y)\), and pitch \(\phi\), its query coverage is
\begin{equation}
G_x=\frac{sz}{f_x|\cos\phi|},\qquad
G_y=\frac{sz}{f_y|\cos\phi|}.
\label{eq:ground-conversion}
\end{equation}
For a tilted camera, the exact ground footprint is obtained by intersecting
the four boundary rays with the ground plane; Equation~\eqref{eq:ground-conversion}
provides a small-field approximation, with \(\phi\) measured from nadir. To
match this estimated query coverage to a map tile spanning \(B_x\times B_y\)
metres, we set the crop fractions as
\begin{equation}
\rho_x=\min\!\left(1,\frac{B_x}{G_x}\right),\qquad
\rho_y=\min\!\left(1,\frac{B_y}{G_y}\right).
\label{eq:adaptive-crop}
\end{equation}
Thus, each AnyVisLoc crop approximates the ground coverage of one map tile
while the five centers retain their order.

Once the coverage and crop centers are defined, the metric offset of crop
\(t\) from the query center and the displacement between adjacent crops are
\begin{equation}
o_t=\begin{bmatrix}G_xu_t & -G_yv_t\end{bmatrix}^{\!\top},
\qquad d_t=o_t-o_{t-1}.
\label{eq:pseudomotion}
\end{equation}
The sign change maps the downward image axis to the upward map axis.
MHFlight and AnyVisLoc use their available geometry to obtain \(d_t\), which
serves as the transition input to the same particle filter.

\subsection{VPR Measurement and PF Initialization}
We formulate the alignment of the ordered crops with the map as Bayesian
filtering. The hidden state is the current crop-center position on the map and
a fixed query-to-map orientation. The known displacement \(d_t\) defines the
state transition, while crop-to-map similarities define the observation
likelihood. A set of \(N_p\) weighted particles approximates the posterior and
is updated through prediction, observation, and resampling.

The metric map centers define the spatial support of the particle filter.
At crop step \(t\), particle \(i\) represents one map alignment hypothesis:
\(p_t^{(i)}\) is its crop-center position on the map, \(\theta^{(i)}\) is its
query-to-map orientation, and \(w_t^{(i)}\) is its normalized posterior weight.
The orientation rotates crop displacements into the map frame. It is sampled
once from eight directions and remains fixed throughout the query.

A frozen VPR encoder \(g\) produces a unit norm global descriptor vector for
each image. The similarity between crop \(I_t\) and map image \(D_j\) is
\begin{equation}
a_{tj}=g(I_t)^\top g(D_j).
\label{eq:sim}
\end{equation}
Comparing \(I_t\) with every map state gives the PF observation
\(a_t=(a_{t1},\ldots,a_{tM})\).

The similarity vector is converted into a likelihood distribution over all
map states:
\begin{equation}
\ell_t=\operatorname{softmax}\!\left(\frac{a_t}{\tau}\right),
\qquad \tau=0.05.
\label{eq:likelihood}
\end{equation}
The first crop defines the initial belief over map states by mixing this
likelihood with the uniform map distribution \(u\):
\begin{equation}
q_0=(1-\alpha)\ell_0+\alpha u,
\qquad \alpha=0.1.
\label{eq:init}
\end{equation}
We draw \(N_p\) map positions from \(q_0\), sample particle orientations
uniformly, and initialize all weights to \(1/N_p\). The uniform component of
\(q_0\) preserves global coverage when the first crop is ambiguous.

\subsection{Pseudo Motion Prediction}
For each later crop, its known displacement is rotated and added to the
particle position:
\begin{equation}
p_t^{(i)}=p_{t-1}^{(i)}+R\!\left(\theta^{(i)}\right)d_t+\eta_t^{(i)}.
\label{eq:predict}
\end{equation}
The motion noise follows \(\eta_t^{(i)}\sim\mathcal{N}(0,\sigma^2I)\), with
\(\sigma=32\)~m. The predicted position is associated with the nearest of
the \(M\) map states:
\begin{equation}
j_t^{(i)}=\arg\min_j\left\|p_t^{(i)}-m_j\right\|_2.
\label{eq:nearest-state}
\end{equation}
Here
\[
R(\theta)=
\begin{bmatrix}
\cos\theta & -\sin\theta\\
\sin\theta & \cos\theta
\end{bmatrix}
\]
is the planar rotation matrix.

\subsection{Observation Update and Resampling}
The observation likelihood at the selected
map state updates the particle weight:
\begin{equation}
w_t^{(i)}\propto w_{t-1}^{(i)}\ell_t\!\left(j_t^{(i)}\right).
\label{eq:update}
\end{equation}
Particles outside the map receive zero support. If all particles leave the
map, they are reinitialized from \(q_0\) before the weights are normalized.
Weight degeneracy is then measured by
\begin{equation}
N_{\mathrm{eff}}=\frac{1}{\sum_{i=1}^{N_p}\left(w_t^{(i)}\right)^2}.
\label{eq:ess}
\end{equation}
When \(N_{\mathrm{eff}}<\frac{2}{3}N_p\), systematic resampling is applied
before the next crop. The final crop is not followed by resampling.

\subsection{Anchor Recovery and Map Ranking}
After the final update, \(p^{(i)}\) denotes the last crop center of particle
\(i\). Under the planar affine model, its query-center estimate is recovered as
\begin{equation}
\bar p^{(i)}=p^{(i)}-R\!\left(\theta^{(i)}\right)o.
\label{eq:anchor}
\end{equation}
Here, \(o=o_{N-1}\) is the known offset of the last crop, and
\(w^{(i)}=w_{N-1}^{(i)}\) denotes the final particle weight.
We apply this operation to every particle and assign each recovered center
\(\bar p^{(i)}\) to its nearest map state \(\bar j^{(i)}\) using the rule in
Eq.~\eqref{eq:nearest-state}. Let \(\mathcal A_j\) contain the indices of all
particles assigned to map state \(j\). The posterior probability of that state
is the sum of their final weights:
\begin{equation}
P_j=\sum_{i\in\mathcal A_j}w^{(i)}.
\label{eq:posterior}
\end{equation}
Sorting all \(M\) states by \(P_j\) produces the final VPR ranking. This
completes one independent query evaluation; the filter is then reinitialized,
and no particle state is transferred between images.

\section{Experiments}
\label{sec:experiments}
\subsection{Experimental Setup}
\label{sec:protocols}
MHFlight, introduced with HE-VPR~\cite{he2026hevpr}, contains two
variable altitude UAV trajectories, 1,970 queries, and 14 map layers from
200 to 850~m. Recall is computed on the 1,680 queries with a map state
within 100~m. Our main database uses the 400~m layer, comprising 2,600
states on a 50~m grid. Since camera intrinsics are unavailable, MHFlight uses
fixed \(\frac{2}{3}\) crops. We calibrate \(\kappa\) through two cross
trajectory folds using SALAD. In the first fold, \(\kappa\) is selected from
\(\{0.5,0.75,\ldots,2.5\}\) by R@1 on Traj1, while Traj2 is excluded from
selection and used only for evaluation. The second fold reverses these roles.
Both folds independently select \(\kappa=1.75\), which is fixed for every backbone. The
multilayer map baseline jointly searches all 14 layers using the same queries
and labels.

AnyVisLoc provides camera intrinsics, pose, and metric map
geometry~\cite{ye2026anyvisloc}. Each scene uses a shared 160~m map
database with 50\% overlap. Both methods begin from the query's center
square: Single query encodes it once, whereas \method{} sets its crop size
with Eqs.~\eqref{eq:ground-conversion} and~\eqref{eq:adaptive-crop}. The
provided pose determines the view center, whose nearest valid map state is
the positive. We evaluate 19,206 queries from 22 scenes; Scenes 10 and 22
are omitted because they do not provide a usable 160~m database. We evaluate
AnyVisLoc as a fixed map retrieval task using the prepared map states and
recall metrics.

All main \method{} comparisons use five observations, 8,192 particles, eight
orientations, and 32~m motion noise. Crop geometry follows the metadata
available in each dataset; all VPR backbones remain frozen, and the same PF
formulation is used throughout. The PF settings are fixed across all backbones
and test scenes, without model or scene specific tuning. Under this common
setup, Single query denotes
standard retrieval and encodes each query once. We report R@1, R@5, R@10,
and R@20, where R@$K$ is the percentage of labeled queries that retrieve a
positive among the top $K$ states. Since Single query is deterministic, we
repeat the main PF comparison with three seeds and report the mean.

To evaluate transfer across descriptor architectures, we use eleven
backbones: SALAD~\cite{izquierdo2024salad},
MixVPR~\cite{alibey2023mixvpr}, DINO-Mix~\cite{huang2024dinomix},
BoQ~\cite{alibey2024boq}, CricaVPR~\cite{lu2024crica},
CosPlace~\cite{berton2022cosplace}, EigenPlaces~\cite{berton2023eigenplaces},
NetVLAD~\cite{arandjelovic2016netvlad}, SuperVLAD~\cite{lu2024supervlad},
AnyLoc~\cite{keetha2023anyloc}, and SelaVPR++~\cite{lu2026selavprpp}. The scale
focused evaluation additionally includes MultiRes NetVLAD~\cite{khaliq2022multires}
and Patch NetVLAD~\cite{hausler2021patchnetvlad} under the same databases and
ground truth. We use SALAD to evaluate PF parameter sensitivity and runtime,
while the geometry analysis compares PF with a full map HMM/Viterbi decoder
and controlled variants using the same crop likelihoods.

Beyond the general backbones, we assess compatibility with the specialized
HE-VPR representation~\cite{he2026hevpr}. Its released height estimator first
processes each MHFlight query to select one map layer. Single query and
\method{} then retrieve within the same selected layer using the same frozen
HE-VPR retrieval backbone, differing only in single image or ordered crop
inference.

\begin{table*}[!t]
\caption{Recall across eleven VPR backbones (\%). Each entry lists deterministic Single query above the mean of \method{} over three seeds.}
\label{tab:coverage}
\centering\fontsize{7.5}{8.3}\selectfont
\setlength{\tabcolsep}{1.0pt}
\renewcommand{\arraystretch}{1.10}
\begin{tabularx}{0.985\textwidth}{@{}cc*{11}{>{\centering\arraybackslash}X}@{}}
\toprule
Dataset & Metric & SALAD & MixVPR & DINO-Mix & BoQ & CricaVPR & CosPlace & EigenPlaces & NetVLAD & SuperVLAD & AnyLoc & SelaVPR++\\
\midrule
\cellcolor{white}& R@1 & \resultpair{59.40}{74.15}{0.64} & \resultpair{53.21}{80.06}{0.10} & \resultpair{56.96}{76.21}{0.19} & \resultpair{46.13}{70.04}{0.36} & \resultpair{62.08}{78.81}{0.52} & \resultpair{51.19}{68.85}{0.54} & \resultpair{57.98}{68.04}{0.30} & \resultpair{41.90}{58.17}{0.74} & \resultpair{41.43}{70.63}{0.59} & \resultpair{42.32}{67.64}{0.41} & \resultpair{32.68}{59.09}{0.12}\\
\rowcolor{tablerow}
\cellcolor{white}& R@5 & \resultpair{86.13}{94.72}{0.17} & \resultpair{80.48}{96.57}{0.09} & \resultpair{83.39}{97.22}{0.07} & \resultpair{75.71}{93.97}{0.09} & \resultpair{82.80}{97.58}{0.24} & \resultpair{78.45}{90.93}{0.21} & \resultpair{85.48}{92.68}{0.21} & \resultpair{71.85}{86.25}{0.12} & \resultpair{69.23}{95.22}{0.21} & \resultpair{75.42}{90.30}{0.31} & \resultpair{70.60}{85.91}{0.39}\\
\cellcolor{white}& R@10 & \resultpair{91.01}{98.81}{0.06} & \resultpair{87.68}{99.52}{0.06} & \resultpair{92.02}{99.72}{0.07} & \resultpair{84.76}{98.41}{0.21} & \resultpair{89.88}{99.05}{0.10} & \resultpair{86.07}{94.33}{0.09} & \resultpair{91.73}{97.52}{0.17} & \resultpair{81.96}{92.50}{0.10} & \resultpair{81.85}{98.59}{0.09} & \resultpair{85.36}{97.68}{0.18} & \resultpair{81.43}{92.64}{0.09}\\
\rowcolor{tablerow}
\cellcolor{white}\multirow{-4}{*}{\raisebox{1.1em}[0pt][0pt]{MHFlight}} & R@20 & \resultpair{94.64}{99.82}{0.00} & \resultpair{95.36}{99.96}{0.03} & \resultpair{97.74}{99.98}{0.03} & \resultpair{91.01}{99.88}{0.06} & \resultpair{95.12}{99.56}{0.03} & \resultpair{91.31}{95.95}{0.06} & \resultpair{95.89}{99.17}{0.00} & \resultpair{90.24}{97.14}{0.12} & \resultpair{90.12}{99.64}{0.06} & \resultpair{94.05}{99.92}{0.03} & \resultpair{90.12}{97.22}{0.24}\\
\midrule
\cellcolor{white}& R@1 & \resultpair{16.32}{27.54}{0.10} & \resultpair{13.62}{21.29}{0.03} & \resultpair{12.38}{20.48}{0.05} & \resultpair{18.04}{31.45}{0.00} & \resultpair{15.67}{24.29}{0.19} & \resultpair{8.80}{13.82}{0.04} & \resultpair{9.82}{15.42}{0.05} & \resultpair{14.80}{24.48}{0.06} & \resultpair{17.81}{28.14}{0.06} & \resultpair{35.10}{55.00}{0.02} & \resultpair{19.53}{34.51}{0.05}\\
\rowcolor{tablerow}
\cellcolor{white}& R@5 & \resultpair{41.92}{61.92}{0.08} & \resultpair{33.55}{47.09}{0.08} & \resultpair{32.13}{48.51}{0.03} & \resultpair{46.24}{65.55}{0.03} & \resultpair{37.24}{53.84}{0.05} & \resultpair{25.77}{34.67}{0.08} & \resultpair{27.01}{37.16}{0.09} & \resultpair{37.72}{54.90}{0.09} & \resultpair{44.99}{63.76}{0.03} & \resultpair{71.34}{91.98}{0.03} & \resultpair{48.42}{73.33}{0.09}\\
\cellcolor{white}& R@10 & \resultpair{54.32}{74.03}{0.06} & \resultpair{44.22}{58.04}{0.09} & \resultpair{43.47}{61.11}{0.04} & \resultpair{57.46}{75.20}{0.02} & \resultpair{48.15}{66.00}{0.04} & \resultpair{35.38}{44.31}{0.03} & \resultpair{37.02}{47.60}{0.05} & \resultpair{48.22}{64.91}{0.12} & \resultpair{57.27}{74.98}{0.11} & \resultpair{80.23}{95.68}{0.03} & \resultpair{61.12}{83.50}{0.01}\\
\rowcolor{tablerow}
\cellcolor{white}\multirow{-4}{*}{\raisebox{1.1em}[0pt][0pt]{AnyVisLoc}} & R@20 & \resultpair{65.43}{83.33}{0.04} & \resultpair{54.26}{66.85}{0.07} & \resultpair{55.04}{72.16}{0.12} & \resultpair{67.23}{82.67}{0.08} & \resultpair{59.55}{76.83}{0.04} & \resultpair{46.07}{53.38}{0.08} & \resultpair{47.65}{57.43}{0.12} & \resultpair{57.99}{73.68}{0.09} & \resultpair{67.98}{83.56}{0.03} & \resultpair{86.75}{97.46}{0.01} & \resultpair{71.62}{89.50}{0.05}\\
\bottomrule
\end{tabularx}
\end{table*}

\subsection{Cross Backbone Performance}
Table~\ref{tab:coverage} demonstrates that the same inference framework
transfers across diverse VPR representations without model specific training.
It reports single query retrieval and \method{} for all eleven frozen
backbones. MHFlight uses fixed crops because calibrated camera coverage is
unavailable, whereas AnyVisLoc uses coverage matched crops. Within each
dataset, both methods share the query set, database, positive labels, and
backbone; only descriptor inference changes.

Averaged across the eleven backbones, \method{} raises R@1 from 49.57\% to
70.15\% on MHFlight and from 16.53\% to 26.95\% on AnyVisLoc. The gains at
R@5, R@10, and R@20 are 14.71, 10.46, and 5.70 points on MHFlight, and
16.94, 16.23, and 14.30 points on AnyVisLoc. The improvements at all four
retrieval depths show that the benefit is not limited to the top ranked
prediction. At the individual backbone level, the R@1 gains range from 10.06 to 29.21
points on MHFlight and from 5.02 to 19.90 points on AnyVisLoc. Even the
strongest single query baselines improve: CricaVPR rises from 62.08\% to
78.81\% on MHFlight, while AnyLoc rises from 35.10\% to 55.00\% on
AnyVisLoc.

\begin{figure}[t]
\centering
\includegraphics[width=\columnwidth,trim=2bp 0bp 0bp 5bp,clip]{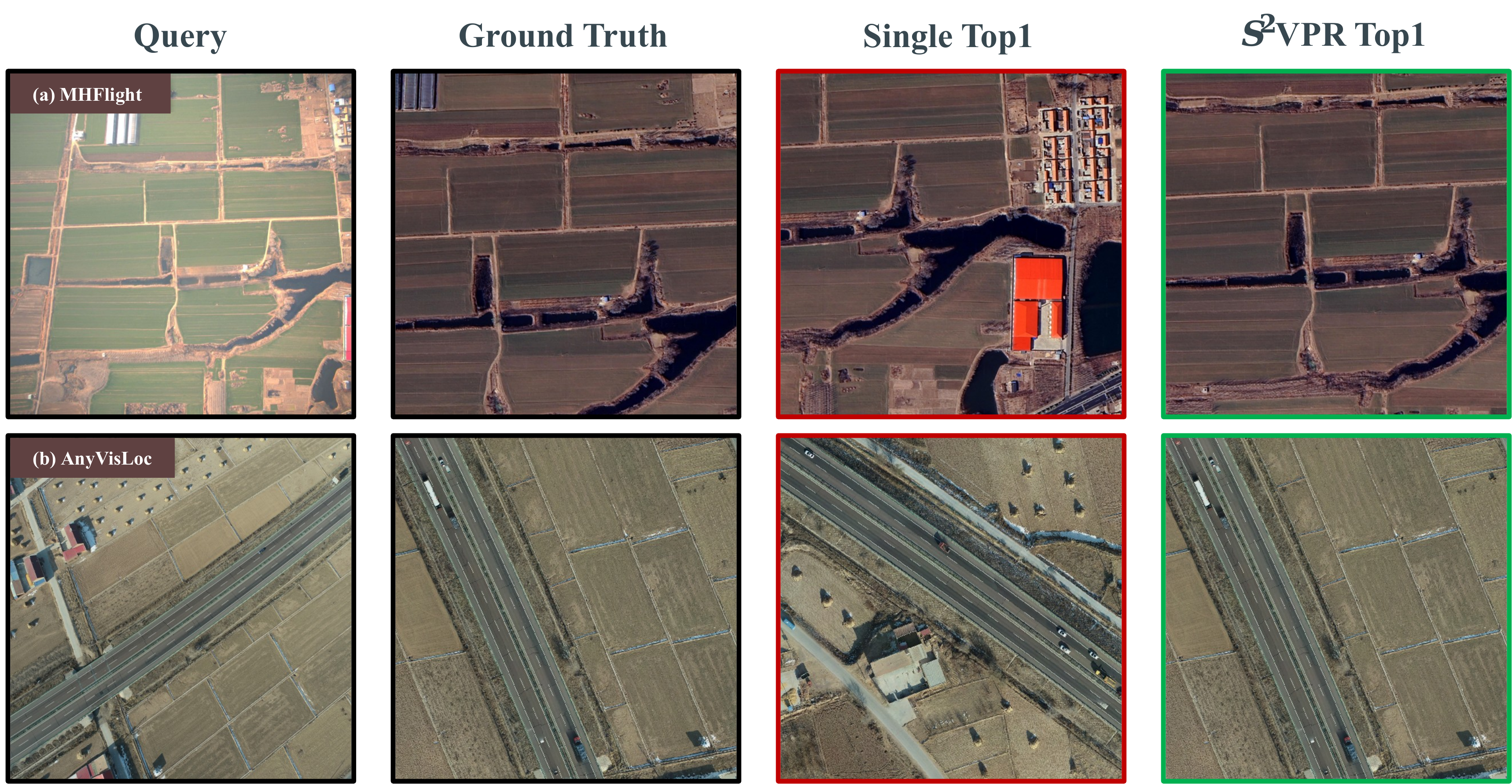}
\caption{Representative SALAD retrievals on MHFlight and AnyVisLoc. Single image retrieval selects visually similar distractors, whereas \method{} ranks the positive reference first by enforcing consistency across ordered crop observations. Red borders mark the original retrieval errors, and green borders mark the results corrected by \method{}.}
\label{fig:qualitative}
\end{figure}

Figure~\ref{fig:qualitative} illustrates the ranking changes behind these
aggregate trends. In repetitive MHFlight farmland, ordered inference moves
the positive SALAD reference from rank 225 to rank 1. In an AnyVisLoc road
scene, it moves the positive from rank 219 to rank 1. In both cases, the full
image descriptor favors a visually similar distractor, while agreement across
the ordered crop observations concentrates the final ranking on the positive
map state.

We next apply ordered crop inference after HE-VPR height selection. We retain
the 891 valid MHFlight queries whose top-1 predicted
height lies within 100~m of the target. For each query, both methods retrieve
only within the same selected layer using the same frozen full-query HE-VPR
descriptors. Under this condition, \method{} raises R@1 from 67.23\% to
79.69\%. Thus, after the selected layer aligns with the query scale, ordered
crop evidence improves top-rank localization while both HE-VPR branches remain
frozen. We also apply the frozen HE-VPR retrieval branch to the fixed 160~m
AnyVisLoc database, where \method{} raises R@1 from 35.62\% to 53.15\%.
These results extend the generality of ordered inference to a specialized
aerial representation.

Table~\ref{tab:pf-sensitivity} evaluates the PF settings with SALAD by
jointly varying 2,048/4,096/8,192 particles, 8/16/32 orientations, and
8/16/32~m motion noise. The resulting 27 configurations form three
$3\times3$ matrices, one for each particle count. All 27 PF configurations
outperform the SALAD Single query baseline on both datasets. Latency is
measured on an RTX~4090 by processing one query at a time. The five crops
generated from each query are encoded together as a batch of five. The reported time
includes query transfer, SALAD inference, similarity computation, filtering,
and ranking, with database descriptors and the map index retained on the GPU.
Single query takes 8.24~ms on MHFlight and 7.46~ms on AnyVisLoc, whereas
\method{} takes 19.03--19.64~ms and 16.17--16.80~ms across the grid. This
small variation indicates that crop encoding and fixed retrieval overheads
dominate within the tested PF range. The highlighted configuration uses 8,192
particles, eight orientations, and 32~m noise, reaching the highest mean R@1
across both datasets: 74.88\% on MHFlight and 27.65\% on AnyVisLoc. AnyVisLoc
is comparatively insensitive to these parameters, while MHFlight benefits
most consistently from larger motion noise.

\begin{table*}[!t]
\caption{SALAD PF parameter sensitivity. Each panel fixes $N_p$, while rows vary $|\Theta|$ and columns vary motion noise $\sigma$. Cells report MHFlight above AnyVisLoc as R@1 (\%) with latency (ms).}
\label{tab:pf-sensitivity}
\centering\fontsize{6.6}{7.1}\selectfont\setlength{\tabcolsep}{4pt}
\begin{tabular*}{0.32\textwidth}{@{\extracolsep{\fill}}rccc@{}}
\multicolumn{4}{c}{$N_p=2{,}048$}\\
\toprule
$|\Theta|\backslash\sigma$ & 8 & 16 & 32\\
\midrule
8 & \gridresult{68.81}{19.40}{26.64}{16.33} & \gridresult{70.83}{19.16}{27.23}{16.23} & \gridresult{73.99}{19.05}{27.06}{16.30} \\
\cmidrule(lr){1-4}
16 & \gridresult{69.76}{19.11}{26.74}{16.17} & \gridresult{70.24}{19.11}{27.29}{16.26} & \gridresult{72.98}{19.03}{27.25}{16.32} \\
\cmidrule(lr){1-4}
32 & \gridresult{67.26}{19.08}{26.72}{16.18} & \gridresult{68.57}{19.12}{27.29}{16.20} & \gridresult{73.10}{19.07}{27.28}{16.27} \\
\bottomrule
\end{tabular*}\hfill
\begin{tabular*}{0.32\textwidth}{@{\extracolsep{\fill}}rccc@{}}
\multicolumn{4}{c}{$N_p=4{,}096$}\\
\toprule
$|\Theta|\backslash\sigma$ & 8 & 16 & 32\\
\midrule
8 & \gridresult{69.70}{19.29}{26.90}{16.33} & \gridresult{71.01}{19.23}{27.36}{16.38} & \gridresult{74.17}{19.24}{27.36}{16.46} \\
\cmidrule(lr){1-4}
16 & \gridresult{68.04}{19.29}{27.21}{16.39} & \gridresult{70.95}{19.27}{27.63}{16.34} & \gridresult{73.75}{19.23}{27.60}{16.51} \\
\cmidrule(lr){1-4}
32 & \gridresult{68.21}{19.22}{27.28}{16.34} & \gridresult{70.89}{19.20}{27.90}{16.38} & \gridresult{73.81}{19.22}{27.67}{16.50} \\
\bottomrule
\end{tabular*}\hfill
\begin{tabular*}{0.32\textwidth}{@{\extracolsep{\fill}}rccc@{}}
\multicolumn{4}{c}{$N_p=8{,}192$}\\
\toprule
$|\Theta|\backslash\sigma$ & 8 & 16 & 32\\
\midrule
8 & \gridresult{68.69}{19.52}{26.94}{16.59} & \gridresult{71.55}{19.53}{27.55}{16.67} & \gridbest{74.88}{19.50}{27.65}{16.77} \\
\cmidrule(lr){1-4}
16 & \gridresult{70.06}{19.54}{27.23}{16.71} & \gridresult{71.37}{19.56}{27.78}{16.72} & \gridresult{73.75}{19.64}{27.89}{16.80} \\
\cmidrule(lr){1-4}
32 & \gridresult{69.29}{19.61}{27.41}{16.62} & \gridresult{70.77}{19.51}{27.75}{16.68} & \gridresult{74.29}{19.53}{27.84}{16.76} \\
\bottomrule
\end{tabular*}
\end{table*}

Table~\ref{tab:runtime-breakdown} further decomposes the selected SALAD
configuration into its online GPU stages. Crop encoding accounts for most of
the runtime on both datasets. Within the particle filter, observation update
is the largest component because particles are associated with map states and
reweighted after every crop; each remaining PF stage takes less than 1~ms.

\begin{table}[t]
\caption{SALAD runtime by inference stage (ms/query).}
\label{tab:runtime-breakdown}
\centering\scriptsize\setlength{\tabcolsep}{3.5pt}
\begin{tabular*}{\columnwidth}{@{\extracolsep{\fill}}lrr@{}}
\toprule
Stage & MHFlight & AnyVisLoc\\
\midrule
Crop encoding & 12.43 & 10.35\\
Similarity & 0.18 & 0.06\\
Likelihood + initialization & 0.38 & 0.29\\
Pseudo motion prediction & 0.72 & 0.58\\
Observation update & 2.40 & 2.09\\
Resampling & 0.55 & 0.40\\
Anchor recovery + ranking & 0.51 & 0.45\\
\bottomrule
\end{tabular*}
\end{table}

\subsection{Scale Robustness with a Fixed Map Database}
Having established transfer across general VPR backbones, we position
\method{} against two common responses to aerial scale mismatch: multiscale
map storage and scale robust VPR representations. We first evaluate whether
ordered inference over one fixed map scale can surpass multiscale retrieval.
Table~\ref{tab:protocol-ablation} reports mean R@1 and the number
of stored map states across all eleven backbones. Here, Original denotes
standard single image retrieval before sequence cropping. On MHFlight,
Original / 400~m uses the fixed map layer, while Original / 14 heights jointly
searches all layers. On AnyVisLoc, Original / 160~m uses the fixed tile
database, while Original / 3 scales jointly searches the 120, 160, and 200~m
databases.

\begin{table}[t]
\caption{Single scale and multiscale map R@1 (\%).}
\label{tab:protocol-ablation}
\centering\scriptsize\setlength{\tabcolsep}{2.0pt}
\begin{tabular*}{\columnwidth}{@{\extracolsep{\fill}}lllrr@{}}
\toprule
Dataset & Inference & Crop / map & States & R@1\\
\midrule
\multirow{3}{*}{MHFlight}
& Single query & Original / 400~m & 2,600 & 49.57\\
& Single query & Original / 14 heights & 36,400 & 58.78\\
& \method{} & Fixed $\frac{2}{3}$ / 400~m & 2,600 & \textbf{70.15}\\
\midrule
\multirow{4}{*}{AnyVisLoc}
& Single query & Original / 160~m & 4,762 & 16.53\\
& Single query & Original / 3 scales & 16,226 & 20.69\\
& \method{} & Fixed $\frac{2}{3}$ / 160~m & 4,762 & 23.07\\
& \method{} & Matched / 160~m & 4,762 & \textbf{26.95}\\
\bottomrule
\end{tabular*}
\end{table}

On MHFlight, the 14 layer database contains 36,400 states, compared with 2,600
states in the 400~m layer, and raises the single
image mean R@1 from 49.57\% to 58.78\%. In contrast, \method{} retains the
2,600 state database and reaches 70.15\%, improving over the fixed database
baseline by 20.58 points and over the multilayer database baseline by 11.37
points. It therefore searches 14 times fewer states and stores 92.86\% fewer
reference images than the multilayer map database.

The same pattern appears on AnyVisLoc. Adding the 120 and 200~m tile sets
to the 160~m database increases the number of states from 4,762 to 16,226
and raises single image R@1 from 16.53\% to 20.69\%. With fixed crops,
\method{} reaches 23.07\% using only the 160~m states. Coverage matched crops
increase this mean to 26.95\%, exceeding multiscale map retrieval by 6.26
points while using 70.65\% fewer states. Although multiscale databases improve
single image retrieval, \method{} achieves higher R@1 on both datasets using
only one map scale.

We next benchmark against established VPR methods that incorporate multiscale
image evidence. MultiRes NetVLAD aggregates an image pyramid into a global
descriptor, whereas Patch NetVLAD reranks its top 100 global candidates using
local patch correspondences. Table~\ref{tab:scale-baselines} keeps the
comparison within the NetVLAD family and uses identical fixed databases and
ground truth.

Relative to standard NetVLAD, MultiRes NetVLAD gains 5.18 points on MHFlight
and 1.36 points on AnyVisLoc. Patch NetVLAD gains 13.93 points on MHFlight
but loses 3.93 points on AnyVisLoc, indicating that the value of local
reranking varies across the two settings. With NetVLAD frozen, \method{} gains
16.27 points on MHFlight and 9.68 points on
AnyVisLoc. It exceeds MultiRes NetVLAD by 11.09 and 8.32 points, respectively,
and Patch NetVLAD by 2.34 and 13.61 points.

\afterpage{%
\begin{table}[t]
\caption{Scale robust comparison on fixed single scale databases at R@1 (\%). Patch NetVLAD includes top 100 local reranking.}
\label{tab:scale-baselines}
\centering\scriptsize\setlength{\tabcolsep}{3.2pt}
\begin{tabular*}{\columnwidth}{@{\extracolsep{\fill}}lrr@{}}
\toprule
Method & MHFlight & AnyVisLoc\\
\midrule
NetVLAD & 41.90 & 14.80\\
MultiRes NetVLAD~\cite{khaliq2022multires} & 47.08 & 16.16\\
Patch NetVLAD~\cite{hausler2021patchnetvlad} & 55.83 & 10.87\\
\method{} (NetVLAD) & \textbf{58.17} & \textbf{24.48}\\
\bottomrule
\end{tabular*}
\end{table}
}

\subsection{Geometry Analysis}
\begin{figure}[t]
\centering
\includegraphics[width=\columnwidth]{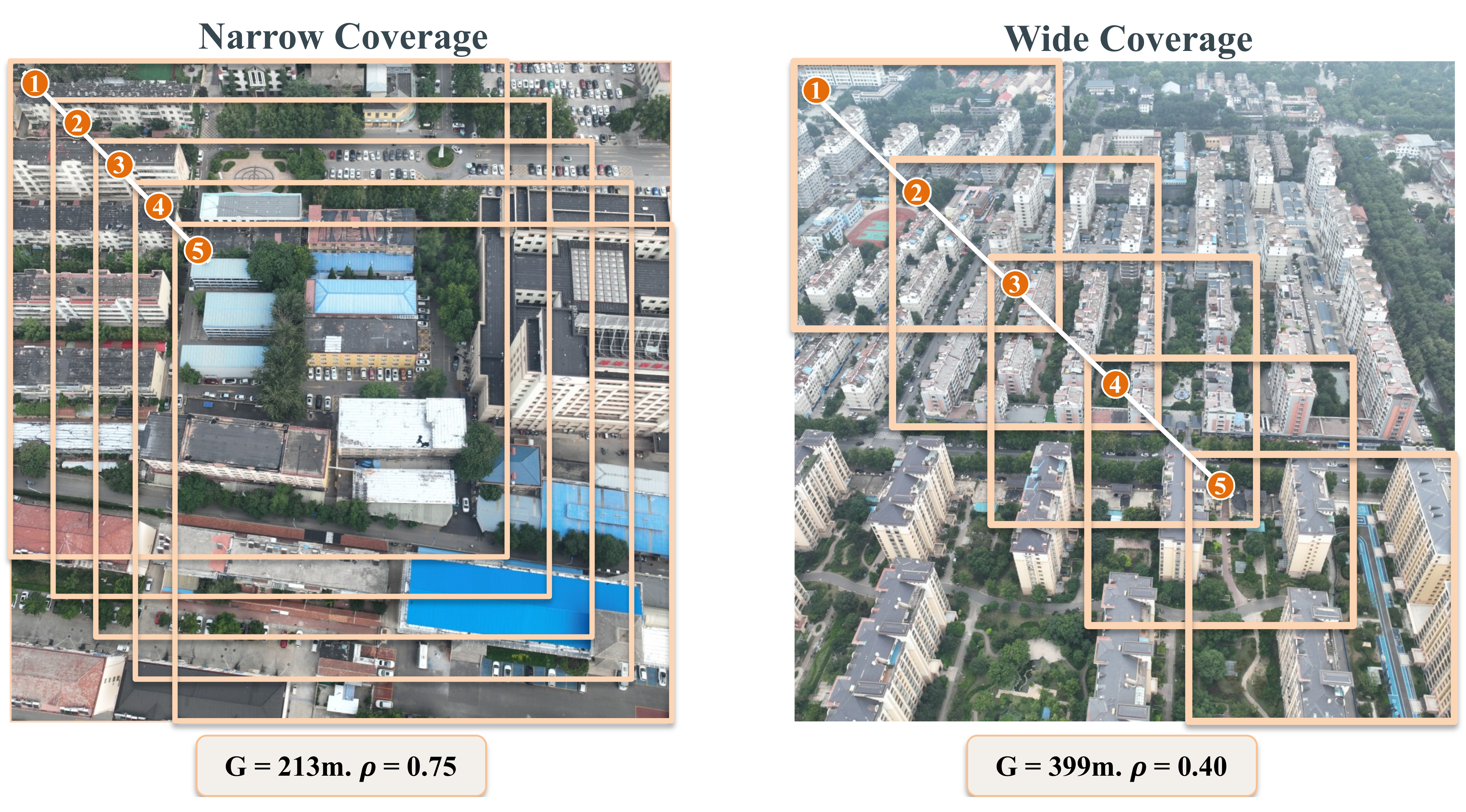}
\caption{Coverage matched cropping on AnyVisLoc. A query with larger ground coverage $G$ uses a smaller crop fraction $\rho$, while both examples retain five ordered observations.}
\label{fig:adaptive-crop}
\end{figure}

We first quantify how calibrated geometry aligns query evidence with the
fixed map scale on AnyVisLoc. Equation~\eqref{eq:ground-conversion} estimates
the ground coverage $(G_x,G_y)$ of the center square from camera intrinsics,
relative altitude, and pitch. Equation~\eqref{eq:adaptive-crop} selects
$(\rho_x,\rho_y)$ so that each of the five crops covers approximately the
same ground area as one 160~m map tile. Queries covering more ground use
smaller crop fractions, while those covering less ground use larger fractions,
as illustrated in Fig.~\ref{fig:adaptive-crop}. Only the crop extent changes;
the order, sequence length, database states, and PF parameters remain fixed.
The fixed and matched rows in Table~\ref{tab:protocol-ablation} therefore
isolate the value of aligning crop coverage with the map tiles.

Matching crop coverage to the map tile improves the cross backbone mean over fixed $\frac{2}{3}$ crops by 3.88, 4.77, 4.16, and 3.66 points at R@1, R@5, R@10, and R@20, respectively. The improvement at every recall depth indicates that coverage alignment strengthens the ranking as a whole. We apply this adaptation only to AnyVisLoc, where camera intrinsics and metric map geometry make query and tile coverage directly comparable. MHFlight provides query height but no calibrated intrinsics or field of view, so its absolute query coverage cannot be recovered reliably. Fixed $\frac{2}{3}$ crops therefore provide the consistent protocol for MHFlight, while AnyVisLoc uses the additional calibration to match each crop to the fixed map scale.

We additionally vary the number of evenly spaced AnyVisLoc observations while
holding the coverage matched crop extent and complete diagonal span fixed.
For $N=3/5/7/9$, the mean R@1 across all eleven backbones is
26.52/26.97/26.61/26.17\%. Five observations also achieve the highest mean
R@5, R@10, and R@20 of 57.54\%, 67.77\%, and 76.11\%, respectively, and the
highest R@1 for every individual backbone. Denser sampling therefore adds
encoding cost without improving recall, supporting the main choice of five
observations.

We then isolate the role of ordered geometry to determine whether the gains
come from the modeled crop displacement rather than simply processing more
image regions. Following classical HMM sequence matching~\cite{hansen2014hmm},
Viterbi uses the same likelihoods, eight orientations, 32~m Gaussian motion,
and query center recovery as the PF. Its transition is discretized over the
four nearest map states, and dynamic programming retains the best path reaching
each state. Crop mean averages the similarities between each crop and every
map state, discarding their relative displacement. Mismatch changes the crop
order to $[0,2,4,1,3]$ while retaining the original centers, Zero removes
pseudo motion, and Random replaces the diagonal path with deterministic random
walks of the same per step lengths. Each result is averaged over the eleven
frozen backbones, and Random is additionally averaged over
three walks.

\begin{table}[t]
\caption{Mean R@1 across eleven backbones for geometry and sequential inference controls (\%).}
\label{tab:causal}
\centering\scriptsize\setlength{\tabcolsep}{2.2pt}
\begin{tabular*}{\columnwidth}{@{\extracolsep{\fill}}lrrrrrr@{}}
\toprule
Dataset & Crop mean & Mismatch & Zero & Random & Viterbi & PF\\
\midrule
MHFlight & 56.04 & 62.71 & 49.85 & 22.12 & 66.57 & \textbf{70.22}\\
AnyVisLoc & 21.99 & 22.91 & 20.33 & 17.70 & 22.83 & \textbf{26.97}\\
\bottomrule
\end{tabular*}
\end{table}

The PF achieves the highest cross backbone mean R@1 on both datasets,
exceeding Viterbi by 3.65 points on MHFlight and 4.14 points on AnyVisLoc.
It also outperforms every control for all eleven individual backbones.
Although the mismatched order retains useful evidence from the same crop set,
restoring the correct order improves R@1 by a further 7.51 and 4.06 points.
Removing motion falls below crop averaging, while random motion degrades most
strongly. These results support the contribution of consistency between the
crop measurements and their modeled displacement.

\section{Conclusion}
We proposed \method, a backbone-agnostic framework for aerial VPR that requires no additional training. It converts overlapping crops from one image into an ordered pseudo sequence and uses an unchanged VPR backbone to measure each crop against the map. A particle filter over the full map evaluates these measurements under the known crop displacement. The framework improves all eleven tested general VPR backbones. With fixed 400~m and 160~m databases, it surpasses multiscale map single image retrieval while reducing map storage by 92.86\% and 70.65\%, respectively. These results establish \method{} as a general inference framework for aerial VPR.

{\renewcommand{\baselinestretch}{0.98}\selectfont
\bibliographystyle{ieeetr}
\bibliography{references}}
\end{document}